\documentclass[letterpaper, 10 pt, conference]{ieeeconf}
\IEEEoverridecommandlockouts
\usepackage[protrusion=false,expansion=true]{microtype}
\usepackage{amsmath,amssymb}
\usepackage{graphicx}
\usepackage{booktabs}
\usepackage{stfloats} 
\usepackage[table]{xcolor}
\usepackage[hidelinks]{hyperref}
\graphicspath{{figures/}}

\definecolor{tableink}{HTML}{263F5A}
\definecolor{tableheader}{HTML}{EDF2F6}
\definecolor{tablefocus}{HTML}{F9EAE6}
\definecolor{rmSizeBackground}{HTML}{FAE7B9}
\definecolor{cleanstandard}{HTML}{B4BFC8}
\definecolor{cleanhistory}{HTML}{445F7C}
\definecolor{cleanproposed}{HTML}{D09A34}
\definecolor{cleangrid}{HTML}{DFE6EB}

\newcommand{\rmbenchscore}{85.56\%}
\newcommand{\robotwinscore}{83.12\%}

\hypersetup{
  pdftitle={TideWAM: A Lightweight World-Action Model with Dynamic Memory Routing for Robotic Manipulation},
  pdfauthor={Wanruo Zhang, Minyang Li, Zhiwei Yang, Yunfei Zhang, Xiao Li}
}
\title{\vspace*{-18pt}\LARGE\bfseries TideWAM: A Lightweight World-Action Model\\with Dynamic Memory Routing for Robotic Manipulation}
\author{Wanruo Zhang$^{1,*}$, Minyang Li$^{1,*}$, Zhiwei Yang$^{2,3}$, Yunfei Zhang$^{4}$, and Xiao Li$^{1,\dagger}$%
\thanks{$^{*}$These authors contributed equally to this work. $^{\dagger}$Corresponding author.}%
\thanks{$^{1}$Shanghai Jiao Tong University, Shanghai, China.\protect\newline
        {\tt\footnotesize\fontencoding{T1}\selectfont wanruozhang@sjtu.edu.cn, sjtu\_lixiao@sjtu.edu.cn}}%
\thanks{$^{2}$Fudan University, Shanghai, China.}%
\thanks{$^{3}$Shanghai Innovation Institute, Shanghai, China.}%
\thanks{$^{4}$Shenzhen ViWiStar Technologies Ltd., Shenzhen, China.}%
\thanks{\protect\rule{0pt}{11pt}This work has been submitted to the IEEE for possible publication. Copyright may be transferred without notice, after which this version may no longer be accessible.}%
}

\begin{document}
\maketitle
\thispagestyle{empty}
\pagestyle{empty}

\begin{abstract}
During manipulation, a robot's visual history grows steadily, but how much of it matters depends on the next action.
Verifying a button press may require comparing recent commands with the button's response, whereas a single early view may suffice to return an object to its original location.
With joint attention, however, a longer history can receive more weight simply because it contains more tokens.
We introduce TideWAM, a lightweight world-action model that reuses past representations while adapting how it reads them at each decision.
A shared predictor appends compressed visual features to memory and updates its forecast without re-encoding past observations.
Three attention experts separately retrieve spatial references, evidence of past interactions, and predicted scene changes. An action-conditioned router independently adjusts each expert's contribution as the decoder refines the action sequence.
With only one billion parameters, TideWAM achieves \rmbenchscore{} mean success on the memory-dependent RMBench benchmark, surpassing a world-action model roughly six times its size, and outperforms larger baselines on RoboTwin 2.0 and a real dual-arm robot.
Code will be released upon acceptance.

\end{abstract}

\section{Introduction}
\label{sec:introduction}

In many robotic manipulation tasks, the current observation alone does not determine what the robot should do next. Moving an object can change its spatial relationship to other objects, obscuring cues that the robot will need later. Conversely, the scene may return to its original appearance even after the robot has performed an operation several times. Under the same instruction, nearly identical visual observations and proprioceptive states can therefore call for different actions (Fig.~\ref{fig:overview}(a)). To distinguish these otherwise ambiguous task states, the robot must draw on past interactions.

Even within a single task, both the cues the robot needs and the extent to which it relies on memory can change (GMP~\cite{gao2026gmp}, PAM~\cite{hu2026pam}). In the Put Back Object task in Fig.~\ref{fig:overview}(a), the robot can compare recent commands with the button's response to assess whether a press succeeded. To return the cake, it must instead recall the original plate, for which a single early view may suffice. An effective memory mechanism must therefore retain relevant information over long periods and adapt to the needs of each stage of the task.

\begin{figure*}[t]
  \input{figures/teaser/figure}
\end{figure*}

Existing manipulation policies use past observations directly (SimpleMemVLA~\cite{yin2026simplememvla}), maintain a recurrent hidden state (MTIL~\cite{zhou2025mtil}), build explicit memory banks (MemoAct~\cite{tan2026memoact}), or cache past keys and values (LingBot-VA~\cite{li2026lingbotva}). A world-action model (WAM) jointly predicts future observations and generates actions, so later frames in a demonstration can also supervise how the model represents earlier interactions. However, representative memory-augmented vision-language-action (VLA) models and WAMs still rely on large pretrained backbones (SimpleMemVLA~\cite{yin2026simplememvla}, MemoryWAM~\cite{yang2026memorywam}), and longer histories can require more storage and computation per decision. How can a compact WAM reuse past computation and limit memory growth while updating its predictions at each decision?

Even when the representation of an observation stays fixed, its relevance can change from one decision to the next. Joint attention normalizes scores across all sources at once. The same scores thus select cues within each source and determine the total attention weight each source receives. This weight can also depend on the number of tokens from each source. As interactions accumulate, the number of historical tokens grows, but the robot's need for historical information need not grow with it. GMP~\cite{gao2026gmp} uses a single binary gate to decide whether to use history. PhysPPF~\cite{li2026physppf} retrieves cues separately but fixes the branch weights at inference. How can a policy adapt both \emph{what to retrieve} within each branch and \emph{how much weight to give} its output as the task progresses?

We propose \textbf{TideWAM}, a lightweight memory-augmented WAM that reuses past representations across decisions and adapts how it reads them during action generation (Fig.~\ref{fig:overview}(b)).
\textbf{(a) Shared world predictor.} Remembering past interactions and anticipating future scenes both require capturing the spatial structure of the environment and how it evolves over time. We therefore use a shared world predictor to encode observations and predict future features in the latent space of a frozen V-JEPA encoder. We use future prediction as auxiliary supervision to help retain cues to scene changes. This design avoids a separate history encoder and a full video generation backbone.
\textbf{(b) Decoupled memory and prediction updates.} V-JEPA Policy~\cite{zhang2026vjepapolicy} lets observation tokens attend to future queries and passes only the observation tokens' keys and values (KVs) to the action decoder. Extending this design to long histories would allow each new forecast to alter earlier representations. Yet a new observation simply adds to the record of past events, even when it changes what we expect to happen next. We use block-causal attention to keep past representations independent of later observations. We also allow future queries to attend to observations while preventing observations from attending to future queries. At each replanning step, we append new observation KVs to a persistent cache and pass the temporary forecast KVs separately to the decoder.
\textbf{(c) Multi-granularity history representations.} Periodic anchors preserve the spatial layout of the scene. Between anchors, we retain selected local visual features to slow cache growth.

Although past representations remain fixed, the decoder can change which cues it retrieves from them as the task progresses. Our \textbf{Mixture of Attention Experts} gives it two complementary views of the same visual history and a separate path to the latest forecast. The \emph{Reference} expert reads only past anchors so that spatial references need not compete with numerous local features for attention. The \emph{Episodic} expert reads both anchors and intervening features to track changes in the scene. The \emph{Foresight} expert reads the layer-wise KVs of the future queries. At each flow step, the router uses the evolving action representation, decision context, and flow time to scale the three expert outputs independently.

We evaluate TideWAM on two simulation benchmarks, RMBench and RoboTwin 2.0, and on a dual-arm PiPER robot (Fig.~\ref{fig:overview}(c)). With approximately one billion parameters, it achieves a mean success rate of \rmbenchscore{} across the nine RMBench tasks, compared with 14.11\% for the short-context V-JEPA Policy and 83.00\% for MemoryWAM, which has roughly six times as many parameters. On RoboTwin 2.0, a single policy achieves \robotwinscore{} across all 50 tasks under the Clean-to-Clean protocol. On three memory-dependent PiPER tasks (Fig.~\ref{fig:real-robot}), TideWAM completes 51 of 60 autonomous trials, compared with 44 for NativeMEM~\cite{wang2026nativemem}.

Our main contributions are as follows:
\begin{enumerate}
  \item \textbf{Reusable visual memory in a lightweight world-action model.} A shared predictor incrementally extends the observation cache across replanning steps and refreshes the forecast at each decision. It operates in the latent space of a joint-embedding predictive architecture (JEPA). Periodic anchors and selected local features slow cache growth while keeping individual past blocks accessible.
  \item \textbf{Dynamic memory routing via a mixture of attention experts.} Three experts separately retrieve spatial references, evidence of past interactions, and cues about predicted scene changes. An action-conditioned router independently scales their outputs at each flow step.
  \item \textbf{Systematic evaluation of memory-dependent manipulation.} We evaluate memory-dependent manipulation on RMBench and on three real-world tasks, and general manipulation on RoboTwin 2.0. TideWAM achieves the highest mean success rate among RMBench methods that use no robot pretraining, subtask labels, or depth, and completes the most trials on the real robot. Ablations show complementary benefits from both histories and the largest routing gains on multi-event tasks.
\end{enumerate}

\section{Related Work}
\label{sec:related-work}

\subsection{Long-Term Memory in Visuomotor Policies}
\label{sec:visual-memory}

Many manipulation policies act on the current observation or a short window of recent frames~\cite{chi2023diffusion}. A short window can omit an object's initial position or evidence of earlier button presses~\cite{chen2026rmbench}. To cover longer intervals, policies process sampled video frames with timestamps~\cite{yin2026simplememvla}, compress observations into recurrent states or compact memory tokens~\cite{zhou2025mtil,wang2026nativemem}, or store visual features in memory banks~\cite{tan2026memoact}.

Policies retain keyframes identified during execution~\cite{yang2026eventvla} or task states at skill boundaries~\cite{sun2026himemwam}. MemoryWAM~\cite{yang2026memorywam} keeps initial and recent frames alongside summaries of earlier observations. DuplexWAM~\cite{wang2026duplexwam} recomputes memory KVs at each replanning step and reuses them during denoising. We adapt WorldKV~\cite{yi2026worldkv} to compress observations into periodic anchors and intervening local features before they enter the predictor. We reuse the resulting KVs across decisions. Past actions can help track progress~\cite{gao2026gmp}, although temporal correlations can encourage a policy to repeat its last action~\cite{wen2020copycat}. Our decoder can use the full command history to identify attempted presses and check for a visible response in the sampled frames.

\subsection{Memory Retrieval and Action Generation}
\label{sec:memory-routing}

Stored memories can guide a high-level planner~\cite{chen2026rmbench,zhao2026mapwam} or directly condition action generation~\cite{hu2026pam,yang2027memorydp}. Some policies use learned gates to blend retrieved features with the current observation before action decoding~\cite{tan2026memoact,shi2026memoryvla}. Within the decoder, GMP~\cite{gao2026gmp} uses a single binary gate to pass or suppress the entire output of history cross-attention. DuplexWAM~\cite{wang2026duplexwam} combines memory, video, and action tokens through masked joint attention.

Predictions of how the scene will change can also guide action generation~\cite{zhang2026vjepapolicy}. PhysPPF~\cite{li2026physppf} attends separately to past, present, and predicted physical features. Action queries can change what each branch retrieves, but the learned weights across branches remain fixed at inference. Our experts attend separately to anchors, the full compressed history, and forecast KVs. Each decoder layer recomputes the three gates at every flow step from the action hidden states, decision context, and flow time.

\section{Method}
\label{sec:method}

\subsection{Problem Formulation and Policy Overview}
\label{sec:problem-and-overview}

We study language-conditioned manipulation under partial observability. At control step $t$, the current head-camera observation block $o_t$ and proprioceptive state $s_t$ may leave the next action ambiguous even for a fixed instruction $\ell$. To resolve this ambiguity, our policy uses two histories. Let $I_u$ denote the head-camera frame at step $u$. On RMBench, the two-frame block ending at $u$ is $o_u=(I_{\max(0,u-4)},I_u)$. The observation history $\mathcal H_t^o$ pairs each past block $o_{t_i}$ with its end state $s_{t_i}$. The command history $\mathcal H_t^a$ contains the joint targets $a_j$ for $j<t$. At each decision, the policy $\pi_\theta$ predicts a chunk $\mathbf A_t$ of $H$ actions according to
\begin{equation}
  \begin{aligned}
    \mathcal H_t^o &= \bigl((o_{t_i},s_{t_i})\bigr)_{t_i<t},\\
    \mathcal H_t^a &= (a_0,\ldots,a_{t-1}),\\
    \mathbf A_t &\sim \pi_\theta(\cdot\mid o_t,s_t,\ell,\mathcal H_t^o,\mathcal H_t^a).
  \end{aligned}
\end{equation}
Both histories extend back to the start of the episode without a fixed sliding window. We retain a compressed visual representation of each sampled block. At a fixed control step $t$, the policy transforms noise into $\mathbf A_t$ over flow-matching time $\tau\in[0,1]$.

\begin{figure*}[t]
  \centering
  \includegraphics[width=\textwidth]{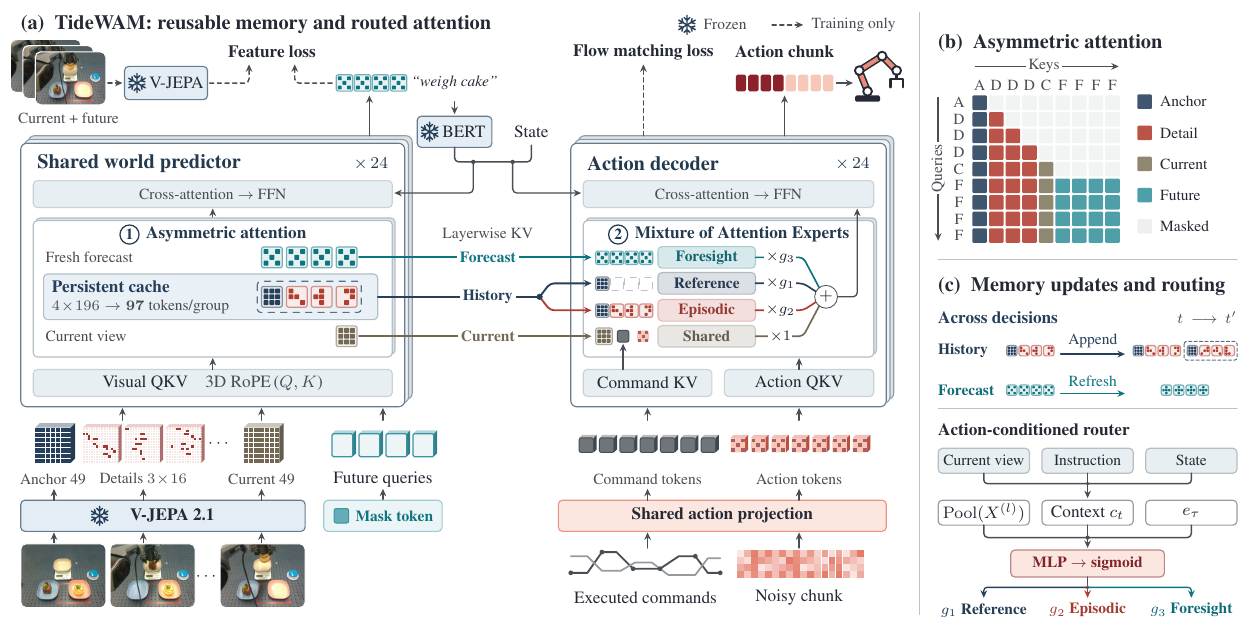}
  \caption{\textbf{TideWAM reuses history and refreshes the forecast.}
  (a) Pooling and selection compress four history blocks from 784 to $49+3\times16=97$ tokens. Reference and Episodic read the same cache with different masks. Foresight reads forecast KVs directly. Only shared control reads executed commands. Each read has its own softmax. Three rank-8 adapters modify the shared query. The schematic uses resized frames and token icons. Dark red marks the executed prefix.
  (b) Future queries can read observations, but not vice versa.
  (c) At each decision, the predictor appends new observation KVs and refreshes the forecast. The router maps action features, decision context and flow time to three independent sigmoid gates.}
  \label{fig:architecture}
\end{figure*}

Our policy processes the observation history $\mathcal H_t^o$ through a shared world predictor and feeds the command history $\mathcal H_t^a$ directly to the action decoder (Fig.~\ref{fig:architecture}). Each predictor layer $l$ supplies the corresponding decoder layer with keys and values for past observations ($\mathrm{KV}_{<t}^{(l)}$), the current observation ($\mathrm{KV}_{t}^{(l)}$), and the future queries ($\mathrm{KV}_{F,t}^{(l)}$). At flow time $\tau$, the decoder forms queries from the action hidden states $X_{t,\tau}^{(l)}$, abbreviated as $X^{(l)}$ for fixed $t$ and $\tau$. The decoder combines a shared control path with three independently gated attention experts to predict the flow velocity.

\subsection{Lightweight Memory-Augmented World-Action Modeling}
\label{sec:world-model}

\subsubsection{Shared World Predictor}
We represent observations and prediction targets in the feature space of a frozen V-JEPA 2.1 encoder~\cite{mur2026vjepa21}. The encoder processes each past or current observation block $o_{t_i}$ independently, producing a grid $Z_i$ of local features. We denote the feature at spatial position $p$ before compression by $z_{i,p}$. Language and proprioception condition the world predictor. A frozen BERT encoder~\cite{devlin2019bert} maps the instruction $\ell$ to token embeddings $L_\ell$, and a learned linear layer projects the normalized proprioceptive state $s_u$ at step $u$ to a single token $P_u$.

The world predictor uses the same Transformer layers to encode the observation history and predict future visual features. Each layer applies self-attention, conditional cross-attention, and a feedforward network in sequence. Through cross-attention, tokens in observation block $i$ attend to the instruction embeddings $L_\ell$ and the state token $P_{t_i}$ from the final step of that block. All future queries attend to the same instruction embeddings and the current state token $P_t$.

\subsubsection{Decoupled Memory and Prediction Updates}
Extending the bidirectional self-attention of V-JEPA Policy~\cite{zhang2026vjepapolicy} to the full history would let later observations and new forecast queries alter the hidden states of earlier blocks. These changes would propagate to the keys and values in deeper layers. We therefore apply an asymmetric mask at every predictor layer (Fig.~\ref{fig:architecture}(b)). Let $\mathcal O_t$ denote all valid observation tokens through step $t$, including the current block, and $\mathcal F_t$ the future queries for this decision. Let $b(m)$ denote the block index of observation token $m$. Before applying softmax, we add $M_{mn}$ to the attention logit for query $m$ and key $n$, where
\begin{equation}
  M_{mn}=\begin{cases}
    0,&m,n\in\mathcal O_t,\ b(n)\le b(m),\\
    0,&m\in\mathcal F_t,\ n\in\mathcal O_t\cup\mathcal F_t,\\
    -\infty,&\text{otherwise}.
  \end{cases}
\end{equation}
Attention is bidirectional within each observation block and causal across blocks. Future queries can attend to all past and current observations and to one another within the forecast window. Observation tokens cannot attend to future queries, so their cached KVs remain valid when the forecast changes. In V-JEPA Policy, the decoder receives information from future queries through the observation KVs. Since our mask blocks this route, the \emph{Foresight} expert reads the forecast KVs directly.

For each new observation block $i$, predictor layer $l$ appends the block's keys $K_i^{(l)}$ and values $V_i^{(l)}$ separately along the sequence dimension. The updated cache is
\begin{equation}
  \mathcal C_i^{(l)}=\operatorname{Concat}\bigl(\mathcal C_{i-1}^{(l)},(K_i^{(l)},V_i^{(l)})\bigr).
\end{equation}

\subsubsection{Multi-Granularity History Representations}

Incremental updates avoid re-encoding past observations, but each new block still adds keys and values at every layer. To slow cache growth, we adapt the anchor-based compression of WorldKV~\cite{yi2026worldkv} to frozen V-JEPA features before they enter the world predictor. We divide the history into groups of four observation blocks. To preserve the coarse scene layout, we form an anchor from the first block of each group by averaging features within nonoverlapping $2\times2$ cells. For each remaining block $i$, we score each local feature $z_{i,p}$ by its mean cosine similarity $d_{i,p}$ to all $N$ unpooled features of its anchor block $\operatorname{anc}(i)$. The $k=16$ positions with the lowest scores form the index set $\mathcal I_i$, where
\begin{equation}
  \begin{aligned}
    d_{i,p} &= \frac{1}{N}\sum_{q=1}^{N}\cos(z_{i,p},z_{\operatorname{anc}(i),q}),\\
    \mathcal I_i &= \operatorname{TopK}_p(-d_{i,p},k).
  \end{aligned}
\end{equation}
At control step $t$, we pool the current observation separately, and only blocks with $t_i<t$ contribute to $\mathrm{KV}_{<t}^{(l)}$.

Control commands have far fewer dimensions than visual observations, so we retain the full command history $\mathcal H_t^a$. During training, we include all demonstrated commands $a_j$ for \mbox{$0\leq j<t$}. At inference, we append only the executed prefix of each predicted action chunk.

\begin{table*}[t]
  \centering
  \caption{RMBench success rates (\%). Overall is the nine-task mean. Bold marks each group's column maxima, including ties.}
  \label{tab:rmbench}
  \footnotesize
  \setlength{\tabcolsep}{2.4pt}
  \renewcommand{\arraystretch}{1.04}
  \def\rmComparableSize#1{\cellcolor{rmSizeBackground}\textbf{#1}}
\def\rmOverall#1{\cellcolor{tableheader}#1}

  \def\rmSubtaskLabels{Subtask labels}
  \def\rmDepth{Depth}
  \def\rmObservePretraining{PT (Observe only)}
  \makeatletter\let\inputrows\@@input\makeatother
  \resizebox{\textwidth}{!}{%
  \begin{tabular}{lcl*{10}{c}}
    \toprule
    & & & \multicolumn{5}{c}{Single-event tasks $M(1)$}
      & \multicolumn{4}{c}{Multi-event tasks $M(n)$} & \\
    \cmidrule(lr){4-8}\cmidrule(lr){9-12}
    Method & Params & Extra information & Put Back & Swap B. & Swap T & Rearr. & Observe
      & Battery & Rank & Cover & Press & \rmOverall{\textbf{Overall}} \\
    \midrule
    \inputrows tables/rmbench_rows.tex
    \bottomrule
  \end{tabular}}
  \par\smallskip
  \begin{minipage}{\textwidth}\scriptsize
    PT denotes robot-policy pretraining on manipulation data outside RMBench, excluding generic vision, language, and video backbone pretraining.
    Subtask labels are stage descriptions, boundaries or completion markers, including automatically generated ones. Depth denotes depth observations in addition to RGB.
    We infer PT for DiM-WAM from its matched training setup with LingBot-VA. Methods above the divider use at least one of these resources. A dash indicates no reported use.
    Parameter estimates exclude offline feature extractors; gold marks sizes rounding to 1.0B.
  \end{minipage}
\end{table*}

\subsection{Dynamic Memory Routing via a Mixture of Attention Experts}
\label{sec:mixture-of-memory-experts}

\subsubsection{Decoupling Content Retrieval from Information Fusion}
Even with fixed historical KVs, changing the action query can change which cues the decoder retrieves. Under joint attention, however, the same softmax determines both the relative weights of tokens within each source and the total attention weight each source receives. For disjoint sources with equal logits, each source receives attention in proportion to its token count. Adding history tokens then increases the weight on history even if the task requires no additional historical cues. To separate retrieval from fusion, we normalize attention independently in a shared control path and three parallel experts (Fig.~\ref{fig:architecture}(a)). An action-conditioned router (Fig.~\ref{fig:architecture}(c)) determines how much of each expert's output to add to the shared control output.

\subsubsection{Source-Specific Attention Experts}
The shared control path lets each action depend on the current observation, past commands, and other actions in the chunk regardless of the expert gates. We reuse the decoder's action projections to encode the full command history $\mathcal H_t^a$ in execution order. Each attention head applies a single softmax across all three inputs. The shared output $O_{\mathrm{shared}}^{(l)}$ enters the fusion with unit weight, while the attention assigned to each command varies with the query.

{\leavevmode\clubpenalty=10000
The two history experts apply different attention masks to the same cache $\mathrm{KV}_{<t}^{(l)}$ (Fig.~\ref{fig:architecture}(a)). The \emph{Reference} expert attends only to past scene anchors, so local details do not compete with spatial references for attention. The \emph{Episodic} expert attends to both the anchors and the intervening visual details. The \emph{Foresight} expert attends only to the transient forecast keys and values $\mathrm{KV}_{F,t}^{(l)}$.\par}

Attention masks control which tokens each expert can access, but they leave the mapping from action hidden states to queries unchanged. With identical queries, the \emph{Reference} and \emph{Episodic} experts would rank the anchor tokens they share in the same order within each head. To let the experts learn distinct retrieval preferences, we adapt the query projection at every decoder layer. The \emph{Reference}, \emph{Episodic}, and \emph{Foresight} experts, numbered 1 to 3, each learn a low-rank update to the shared query projection. All four paths normalize attention independently over the tokens visible to them.

\subsubsection{Action-Conditioned Dynamic Routing}
Expert weights can change at two time scales. The decision context changes as the robot acts, and the action hidden states evolve as the decoder refines a chunk. At each decision, we project features from the current observation, instruction, and proprioceptive state into a context vector $c_t$ shared across decoder layers and flow steps. At each flow step, the two-layer router $R^{(l)}$ in decoder layer $l$ computes one gate per expert:
\begin{equation}
  \bigl[g_1^{(l)},g_2^{(l)},g_3^{(l)}\bigr]=\sigma\!\left(R^{(l)}\!\left([\operatorname{Pool}(X^{(l)}),c_t,e_\tau]\right)\right).
\end{equation}
Here, $\operatorname{Pool}$ averages the action hidden states $X^{(l)}$ over valid action positions, and $e_\tau$ encodes the flow-matching time $\tau$. The elementwise sigmoid $\sigma$ assigns each expert a scalar weight shared across heads and action positions.

With unit weight on the shared control path and $O_1^{(l)}$ to $O_3^{(l)}$ denoting the expert outputs, the fused output of each attention head in layer $l$ is
\begin{equation}
  O^{(l)}=O_{\mathrm{shared}}^{(l)}+g_1^{(l)}O_1^{(l)}+g_2^{(l)}O_2^{(l)}+g_3^{(l)}O_3^{(l)}.
\end{equation}
At inference, the decoder uses the fused features to predict the velocity $v_\theta$ for each Euler update of the action chunk.

\subsection{Joint Training and Closed-Loop Execution}
\label{sec:training-and-inference}

We keep the V-JEPA and BERT encoders frozen and jointly train the world predictor and action decoder. For each demonstrated action chunk $\mathbf A_t^*$, we sample Gaussian noise $\epsilon\sim\mathcal N(0,I)$ and a flow time $\tau\in[0,1]$. The linearly interpolated chunk and its target velocity are
\begin{equation}
  \mathbf A_t^\tau=(1-\tau)\epsilon+\tau\mathbf A_t^*,\qquad v^*=\mathbf A_t^*-\epsilon.
\end{equation}
The decoder predicts the velocity $v_\theta$ given the noisy chunk $\mathbf A_t^\tau$ and flow time $\tau$. For each sample, we compute the mean absolute error between the predicted features $\hat Z_t^F$ and the target features $Z_t^F$ over valid future visual tokens and the mean squared error between $v_\theta$ and $v^*$ over valid action steps. We average both losses across the batch and minimize their weighted sum
\begin{equation}
  \mathcal L = \lambda_w\underbrace{\operatorname{MAE}_{\mathrm{valid}}(\hat Z_t^F,Z_t^F)}_{\mathcal L_{\mathrm{world}}}
    + \lambda_a\underbrace{\operatorname{MSE}_{\mathrm{valid}}(v_\theta,v^*)}_{\mathcal L_{\mathrm{action}}}.
\end{equation}
Future frames from the demonstration supply only the target $Z_t^F$ and never enter the policy as inputs.

During execution, the predictor extends the visual cache at each decision by encoding only the new observation blocks and generates a fresh forecast. The decoder reuses the historical and forecast keys and values across all flow steps of that decision. At each flow step, it recomputes the action queries, retrieved features, and expert gates.

\setlength{\textfloatsep}{\baselineskip}
\setlength{\dbltextfloatsep}{\baselineskip}
\section{Experiments}
\label{sec:experiments}

We evaluate TideWAM in simulation and on a dual-arm PiPER robot, and use RMBench ablations to isolate the roles of visual history, command history, and dynamic routing.

\subsection{Experimental Setup}
\label{sec:setup-and-metrics}

\noindent\textbf{Benchmarks and metrics.} RMBench~\cite{chen2026rmbench} comprises five single-event tasks $M(1)$ and four multi-event tasks $M(n)$. We train a separate policy on 50 demonstrations per task. On RoboTwin 2.0~\cite{chen2025robotwin}, we jointly train a single policy on all 50 tasks using 50 clean demonstrations per task. We evaluate it with seen instructions in clean scenes that pass RoboTwin's expert check. On both benchmarks, we run 100 episodes per task and report the mean success rate across tasks.

\noindent\textbf{Training.} We freeze V-JEPA and BERT and jointly train the world predictor and action decoder without subtask or routing labels. We use AdamW with a learning rate of $10^{-4}$, a weight decay of 0.01, and $\lambda_w=\lambda_a=1$. On RMBench, we perform 50,000 updates per task with a batch size of 64 and a constant learning rate. On RoboTwin, we perform 60,000 updates in total with a batch size of 128 and decay the learning rate to $10^{-6}$ with a cosine schedule. The RMBench policy has 1.01B parameters, of which 600M are trainable.

\begin{table}[!b]
  \centering
  \caption{RoboTwin 2.0 (Clean $\rightarrow$ Clean) success rates (\%).}
  \label{tab:robotwin}
  \linespread{1}\selectfont
  \footnotesize
  \setlength{\tabcolsep}{2pt}
  \renewcommand{\arraystretch}{1.08}
  \setlength{\unitlength}{1.36pt}
  \def\cleantick#1{\put(#1,0){\makebox(0,0)[b]{#1}}}
  \def\cleanaxis{%
    \begin{picture}(50,5)(50,0)%
      \cleantick{50}\cleantick{60}\cleantick{70}\cleantick{80}\cleantick{90}\cleantick{100}%
    \end{picture}%
    \makebox[31pt][r]{Avg.~$\uparrow$}}
  \def\cleanbar#1#2{%
    \begin{picture}(50,5)(50,0)%
      \multiput(50,0)(10,0){6}{\color{cleangrid}%
        \rule[-\arraystretch\dp\strutbox]{0.35pt}{\dimexpr\arraystretch\ht\strutbox+\arraystretch\dp\strutbox\relax}}%
      \put(50,0){\color{clean#1}\rule[-0.4pt]{\dimexpr#2\unitlength-50\unitlength\relax}{6.2pt}}%
      \put(#2,0){\color{white}\rule[-1pt]{28pt}{7.5pt}}%
      \put(#2,0){\kern2pt#2\%}%
    \end{picture}}
  \makeatletter\let\inputrows\@@input\makeatother
  \begin{tabular*}{\columnwidth}{@{\extracolsep{\fill}}lccl@{}}
    \toprule
    Method & Params & History & \cleanaxis \\
    \midrule
    \inputrows tables/robotwin_rows.tex
    \bottomrule
  \end{tabular*}
  \par\smallskip
  \begin{minipage}{\columnwidth}\scriptsize
    Bars start at 50\%. Gray: baselines without history (--); blue: baselines with history ($\checkmark$); gold: ours. We compare only with V-JEPA Policy and the seven best jointly trained policies evaluated by the RoboTwin Team~\cite{robotwin2026board}. We train and evaluate TideWAM and V-JEPA Policy. Parameter estimates exclude offline feature extractors.
  \end{minipage}
\end{table}

\begin{figure*}[!b]
  \centering
  \includegraphics[width=\linewidth]{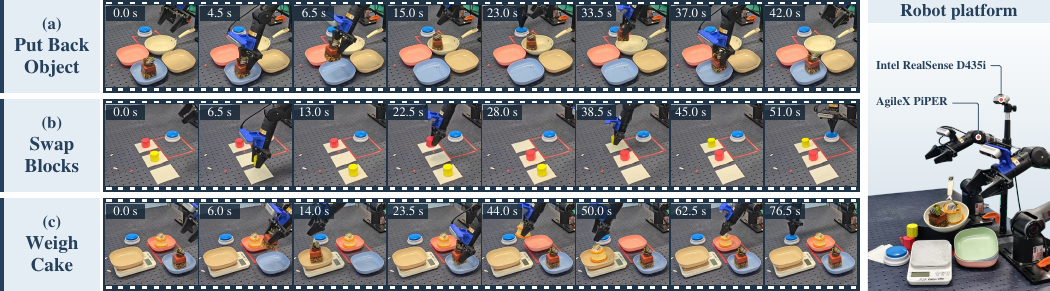}
  \centerfigcaptionstrue
  \caption{\textbf{PiPER task sequences and platform.} Cropped frames are timed from each row's start. The platform background was replaced.}
  \label{fig:real-robot}
\end{figure*}

\noindent\textbf{Inference.} TideWAM takes head-camera images, proprioception, and a language instruction as input. On RoboTwin, two wrist cameras supplement the current view. We sample the visual history from the head camera every four control steps and replan after executing the first 16 of $H=32$ predicted commands. On RMBench, we use 196 queries per horizon (8, 16, 24, 32 steps) and ten Euler updates per chunk.

\noindent\textbf{Baselines.} We train V-JEPA Policy~\cite{zhang2026vjepapolicy}, our short-context baseline, for 80,000 updates per RMBench task and 60,000 updates on RoboTwin. The RMBench scores of Diffusion Policy (DP)~\cite{chi2023diffusion}, $\pi_{0.5}$~\cite{physical2025pi05}, and X-VLA~\cite{zheng2025xvla} come from RMBench~\cite{chen2026rmbench}, and those of the remaining baselines from the papers cited in Table~\ref{tab:rmbench}. Other RoboTwin scores are those measured by the RoboTwin Team~\cite{robotwin2026board}. On PiPER, we train V-JEPA Policy, $\pi_{0.5}$, the Mem-0 executor~\cite{chen2026rmbench}, and NativeMEM~\cite{wang2026nativemem} on the same demonstrations.

\subsection{Simulation Results}
\label{sec:memory-dependent-manipulation}

\noindent\textbf{Memory-dependent manipulation on RMBench.} TideWAM achieves a mean success rate of \rmbenchscore{} across nine tasks (Table~\ref{tab:rmbench}), 17.67 percentage points above EventVLA~\cite{yang2026eventvla}, the next best method without extra information. TideWAM also outperforms two baselines that use extra information, surpassing the similarly sized PHASE-X-VLA~\cite{yang2026phase} by 12.11 points and the 6.0B-parameter MemoryWAM~\cite{yang2026memorywam} by 2.56 points.

On the four multi-event tasks, TideWAM achieves 96.0\% success, compared with 81.5\% for MemoryWAM and 97.0\% for both SimpleMemVLA~\cite{yin2026simplememvla} and BridgeVLA++~\cite{li2026bridgeplus}, which use subtask labels. In Press Button, TideWAM completes 96 of 100 trials, while no other method without extra information exceeds 8\%. Without visual or command history, success falls to 4\% or 0\%, respectively. Commands record attempted presses, while images can reveal their outcomes. Both may help the robot decide when to confirm.

Observe and Pick Up remains challenging for TideWAM (0\%). In the \href{https://github.com/RoboTwin-Platform/RMBench/blob/7d1cdfc7661c273a7a5c5f6126e2d1a7f0a3f4b7/envs/observe_and_pickup.py\#L159-L186}{RMBench implementation}, the reference object is occluded much earlier during evaluation than in expert demonstrations. The CAMP authors~\cite{wang2026camp} report that only the first frame showed the reference in their evaluation. Matching the hidden reference to one of five objects couples memory retrieval with fine-grained visual discrimination~\cite{chen2026rmbench}, potentially favoring policies with stronger object-level visual priors.

{\clubpenalty=10000
\noindent\textbf{Multi-task manipulation on RoboTwin 2.0.}
\label{sec:beyond-rmbench}
With the same camera views and number of training updates, TideWAM achieves \robotwinscore{} mean success across 50 tasks, 3.64 percentage points above the short-context V-JEPA Policy (79.48\%, Fig.~\ref{fig:overview}(c)). TideWAM reaches at least 90\% success on 27 tasks, compared with 19 for V-JEPA Policy. The largest gains occur in Handover Block (+38 points) and Open Microwave (+34 points), where retaining past interactions may help track progress across manipulation stages. These results suggest that explicit memory can also benefit general-purpose manipulation. With 1.0B parameters, TideWAM ranks first among the policies in Table~\ref{tab:robotwin}, 5.36 points ahead of Fast-WAM~\cite{yuan2026fastwam} (6.0B).\par}

\subsection{Real-World Experiments}
\label{sec:real-world-manipulation}

\noindent\textbf{Setup.} We collected 60 demonstrations per task on a dual-arm PiPER robot (Fig.~\ref{fig:real-robot}), recording $320\times240$ overhead RGB images, joint angles, and gripper openings at 30\,Hz. We train each policy on 54 of the 60 demonstrations for 50,000 updates and replan every 16 steps.

\noindent\textbf{Tasks.} \emph{Put Back Object} requires recalling the cake's original plate, while \emph{Swap Blocks} requires tracking the order of transfers. In \emph{Weigh Cake}, the layout recurs after each weighing, so the robot must recall which cakes it has weighed.

\noindent\textbf{Protocol.} We evaluate each policy in 20 trials per task (Table~\ref{tab:piper-trials}). Trials start from matched layouts with empty memory. A trial succeeds only if the robot autonomously completes the full sequence, including the button press.

\begin{table}[!ht]
  \centering\footnotesize
  \setlength{\topsep}{0pt}%
  \setlength{\abovecaptionskip}{3pt}%
  \caption{PiPER closed-loop evaluation (successes/trials)}
  \label{tab:piper-trials}
  \def\rmComparableSize#1{\cellcolor{rmSizeBackground}\textbf{#1}}
\def\rmOverall#1{\cellcolor{tableheader}#1}
  \makeatletter\let\inputPiperRows\@@input\makeatother
  \renewcommand{\arraystretch}{1.04}%
  \newcommand{\piperHeading}[2]{\shortstack[c]{#1\vphantom{g}\\[1pt]#2}}%
  \newcommand{\piperScores}{%
    \begin{tabular}{lcccccc}
      \toprule
      \raisebox{4pt}{Policy} & \raisebox{4pt}{Params} & \piperHeading{Inference}{(ms)} &
      \piperHeading{Put Back}{Object} & \piperHeading{Swap}{Blocks} &
      \piperHeading{Weigh}{Cake} & \rmOverall{\bfseries\piperHeading{Mean}{(\%)}}\\
      \midrule
      \inputPiperRows tables/piper_trials.tex
      \bottomrule
    \end{tabular}}%
  \newlength{\piperNatural}%
  \setlength{\tabcolsep}{0pt}\settowidth{\piperNatural}{\piperScores}%
  \setlength{\tabcolsep}{\dimexpr(\columnwidth-\piperNatural)/14\relax}%
  \piperScores\par\smallskip
  \begin{minipage}{\columnwidth}\scriptsize
    Mean success averages all three tasks.
  \end{minipage}
\end{table}

\noindent\textbf{Results.} TideWAM completes 51 of 60 trials (85.00\%), compared with 44 (73.33\%) for NativeMEM, which has nearly four times as many parameters. The other three policies observe at most the initial frame and a fixed recent window, and none completes more than five trials. On Swap Blocks and Weigh Cake, where the robot must track completed operations, TideWAM succeeds in 38 of 40 trials and NativeMEM in 26. NativeMEM leads on Put Back Object (18/20 versus 13/20).

\subsection{Ablation Studies and Analysis}
\label{sec:ablations}

We retrain five variants on the same demonstrations for 50,000 updates per RMBench task (Table~\ref{tab:ablations}).

\begin{table}[!ht]
  \centering
  \newcommand{\ablationText}[2]{#1}
    \caption{RMBench ablations. Changes in parentheses (pp).}
  \label{tab:ablations}
  \footnotesize
  \renewcommand{\arraystretch}{1.08}
  \setlength{\tabcolsep}{1.7pt}
  \newcommand{\ablationScore}[2]{#1\,\makebox[31pt][l]{\scriptsize\textcolor{tableink}{#2}}}
  \newcommand{\ablationRows}{%
  \begin{tabular}{lrrr}
    \toprule
    Variant & $M(1)$ & $M(n)$ & Overall (\%) \\
    \midrule
    \rowcolor{tablefocus}
    \textbf{TideWAM} (full) & 77.20 & \textbf{96.00} & \ablationScore{\textbf{85.56}}{} \\
    \midrule
    \multicolumn{4}{l}{\textit{Retrained variants}} \\
    \quad w/o visual history & 64.00 & 47.75 & \ablationScore{56.78}{$(-28.78)$} \\
    \quad w/o command history & 48.40 & 72.50 & \ablationScore{59.11}{$(-26.44)$} \\
    \quad w/o attention experts (joint attention) & 77.00 & 85.25 & \ablationScore{80.67}{$(-4.89)$} \\
    \quad w/o dynamic routing (static weights) & \textbf{77.80} & 85.00 & \ablationScore{81.00}{$(-4.56)$} \\
    \quad w/o independent gates (shared gate) & 59.60 & 94.25 & \ablationScore{75.00}{$(-10.56)$} \\
    \bottomrule
  \end{tabular}}
  \newlength{\ablationNaturalWidth}
  \setlength{\tabcolsep}{0pt}\settowidth{\ablationNaturalWidth}{\ablationRows}
  \setlength{\tabcolsep}{\dimexpr(\columnwidth-\ablationNaturalWidth)/8\relax}
  \ablationRows
\end{table}

\begin{figure}[!t]
  \centering
  \includegraphics[width=\columnwidth]{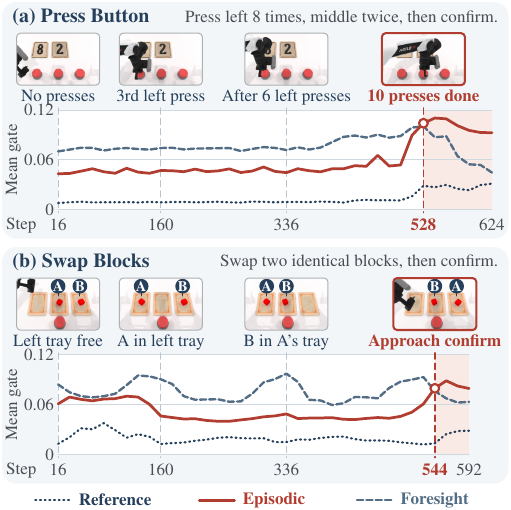}
  \caption{\textbf{Expert gates in two successful RMBench episodes,} averaged over 24 layers and ten flow steps. Circles mark the first replan with Episodic above Foresight. Press counts follow the gripper trajectory. A and B identify the blocks in the cropped frames. Gate values alone do not measure each expert's influence on actions.}
  \label{fig:routing-traces}
\end{figure}

\noindent\textbf{Visual and command histories.} The two histories provide complementary cues. Removing visual history lowers the mean success rate by 28.78 points. Past views preserve cues that later disappear, such as which lid hides each color in Cover Blocks. Removing command history lowers the mean by 26.44 points. Past commands help distinguish task stages that look alike. In Swap Blocks, for example, two identical blocks trade places, so the same trays are occupied before and after the swap.

\noindent\textbf{Dynamic memory routing.} Replacing joint attention with separate attention paths and static weights improves mean success by 0.33 percentage points. Conditioning the weights on the decision context and evolving action features adds 4.56 points. Dynamic routing raises multi-event success from 85.0\% to 96.0\%, with little change on single-event tasks. The largest gains occur in Press Button (+23 points) and Blocks Ranking (+16 points). As these tasks progress, the relevance of past interactions and anticipated scene changes may shift, making fixed expert weights less suitable across different stages.

Replacing three independent gates with one shared gate lowers mean success by 10.56 points. Success on Swap Blocks falls from 100\% to 1\%, while the mean across the other eight tasks changes little.

\noindent\textbf{Routing during execution.}
\label{sec:routing-traces}
\label{sec:memory-use}
During repeated presses and block transfers (Fig.~\ref{fig:routing-traces}), the mean Foresight gate exceeds the Episodic gate. This ordering reverses as the robot approaches confirmation (steps~528 and~544) and persists thereafter. Both tasks require a transition from executing a sequence to verifying its completion. The observed gate transitions are consistent with a shift from anticipating upcoming scene changes to retrieving evidence of past interactions.

\section{Conclusions}
\label{sec:conclusion}

We presented TideWAM, a world-action model that reuses visual features across decisions and adapts how it retrieves them for control. With approximately one billion parameters, it achieves mean success rates of \rmbenchscore{} on RMBench and \robotwinscore{} on RoboTwin 2.0 and completes 51 of 60 autonomous trials on a dual-arm PiPER robot. Visual and command histories provide complementary cues, while dynamic routing particularly benefits tasks requiring repeated interactions. Future work will improve memory for object identity and retain only the interactions needed for later decisions.

\end{document}